\documentclass[10pt,twocolumn,letterpaper]{article}

\usepackage{cvpr}

 \usepackage[table]{xcolor}

\usepackage{multirow} 
\usepackage{booktabs}
\usepackage{pifont}  
\usepackage{graphicx}\newcommand{\cmark}{\ding{51}}  \newcommand{\xmark}{\ding{55}}

\definecolor{cvprblue}{rgb}{0.21,0.49,0.74}
\usepackage[pagebackref,breaklinks,colorlinks,allcolors=cvprblue]{hyperref}

\def\confName{CVPR}
\def\confYear{2027}

\title{Segment-Level Reward Optimization for Temporally Grounded and Fine-Grained Video Descriptions}

\author{Awais Rauf\textsuperscript{1} \quad Ahmed Hasssan\textsuperscript{2} \quad Gabriel Weisz\textsuperscript{2} \quad Gregory Slabaugh\textsuperscript{3}\\ \textsuperscript{1}Queen's University Belfast \quad \textsuperscript{2}Advanced Micro Devices \quad \textsuperscript{3}Queen Mary University of London}

\begin{document}
\maketitle
\begin{abstract}
As large language models (LLMs) based agents increasingly serve as interfaces for retrieving and reasoning over multimodal information, structured video descriptions offer an efficient textual representation of video content.
Existing approaches to dense video captioning primarily rely on supervised fine-tuning (SFT) with curated instruction-response data, which is costly to scale and can limit generalization by optimizing against fixed annotations.
Reinforcement learning (RL) offers an alternative through reward-based optimization, but recent advances in video understanding have largely focused on query-specific objectives. Unlike query-specific tasks, generating open-ended descriptions requires identifying distinct events amid complex spatiotemporal dynamics, preserving fine-grained visual details from redundant video content, and avoiding repetition and degeneration during long-form generation. 
To address these challenges, we propose SegDetail, a decoupled reinforcement learning framework that combines sparse temporal supervision with segment-level visual feedback to improve the generation of event-driven video descriptions.
To this end, we introduce three complementary rewards for evaluating generated descriptions: a temporal localization reward that leverages sparse grounding annotations to encourage accurate event boundaries, a teacher-based segment-level reward that uses privileged visual information and token-constrained scoring to assess fine-grained details, and a binary degeneration reward that penalizes repetition and structural violations. 
Extensive experiments across five temporal grounding benchmarks demonstrate that our method generates more informative and temporally grounded descriptions, improving description-based localization performance over the base model by 17.6, 9.1, and 4.7 percentage points in R1@0.3 on QVHighlights, Charades-STA, and TVGBench, respectively.

\end{abstract}
\vspace{-12pt} 
\section{Introduction}
\label{sec:intro}

As large language models (LLMs) increasingly serve as autonomous agents and interfaces for interacting with the world, textual representations are becoming crucial for efficient search, retrieval, and reasoning over multimodal information~\cite{hsu2026rethinking,zhang2026recursive,clarke2026boolean, rauf2026hpp}.
In particular, structured, event-driven video captions can allow text-native agents to retrieve and reason over videos efficiently without needing to process the large video datasets directly. 
To enable vision-language models to generate such captions, supervised fine-tuning (SFT) is a prominent approach, adapting models with large, curated instruction-response datasets~\cite{huang2024vtimellm,ren2024timechat,lita,zengtimesuite}. However, collecting these annotated datasets is expensive and difficult to scale. Furthermore, event-driven video captioning is inherently open-ended, as the same video can be accurately described through different event boundaries and levels of detail. Training against fixed reference descriptions may therefore constrain the diversity of valid outputs and limit generalization beyond the training task.

Reinforcement learning with verifiable rewards (RLVR)~\cite{shao2024deepseekmath,lambert2024tulu} has emerged as a promising alternative to SFT, enabling models to learn from automatically verifiable feedback without relying on explicit reference responses. Recent studies have extended RLVR to video understanding, including temporal grounding, spatiotemporal perception,
and long-video reasoning~\cite{
wang2025timer1,zheng2026TaRO,zhang2026thinking,li2025videochatr1} For instance, Time-R1~\cite{wang2025timer1} and TaRO~\cite{zheng2026TaRO} leverage reinforcement learning with temporal grounding rewards to improve query-specific event localization and reasoning directly from video. However, these methods primarily optimize query-specific tasks directly from video and struggle to generate holistic, event-driven descriptions useful for those same tasks.
\begin{figure*}[t]
\vspace{-5pt}

    \centering
    \includegraphics[width=1\linewidth]{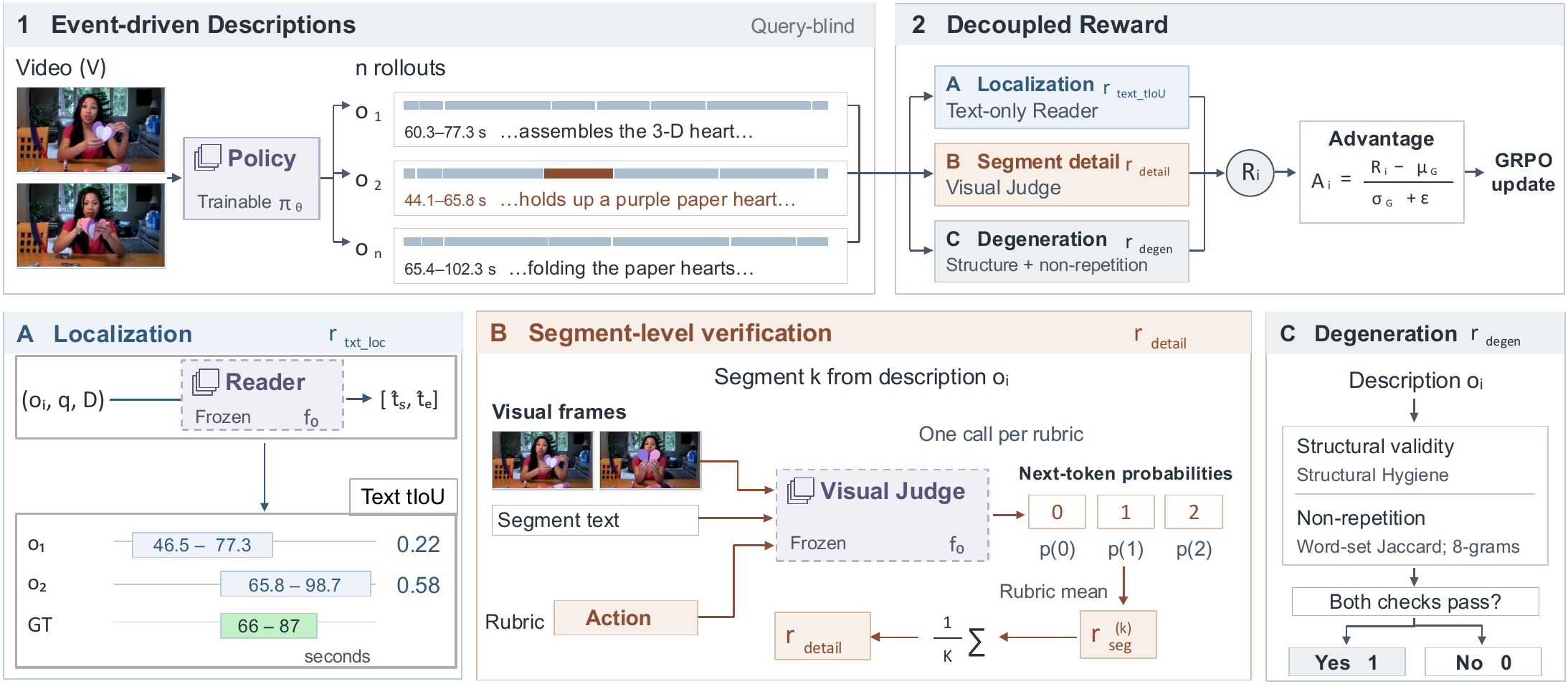}
\vspace{-15pt}
\caption{\textbf{Overview of our training framework.}
Given an input video, a trainable policy generates $n$ event-driven description rollouts. Each rollout is evaluated using three reward terms: (A) text-based temporal localization, (B) visual verification of segment-level details, and (C) structural validity and non-repetition. The combined rewards guide policy optimization through Group Relative Policy Optimization (GRPO).}

    \label{fig:main_method}
    \vspace{-15pt}
\end{figure*}

Unlike narrow video understanding tasks, generating event-driven descriptions requires a holistic understanding of videos at multiple scales under limited and sparse supervision. First, identifying and temporally localizing distinct events is challenging due to complex spatial and temporal dynamics, overlapping actions, and interactions among entities. Second, capturing sufficient fine-grained visual details requires distinguishing salient information from redundant visual content across numerous frames, while sparse grounding rewards provide limited supervision for preventing omissions and hallucinations. Finally, the abundance of redundant visual information and the need for long-form generation lead to repetitive, generic descriptions and degeneration loops. 

To address these challenges, we propose SegDetail, a decoupled two-stage reinforcement learning framework that trains small vision-language models (VLMs) to generate informative, temporally grounded, and query-agnostic event-driven video descriptions. The key idea is to decouple reward evaluation from description generation, enabling the model to learn comprehensive and reusable video representations from sparse temporal supervision (e.g., annotated query intervals cover only 10.1\% of the total training video duration).
To this end, we design three complementary rewards to address the challenges identified above. First, a text-based temporal localization reward evaluates the ability of generated descriptions to support query-specific event localization, encouraging accurate temporal boundaries and discriminative event details. 
However, sparse grounding supervision provides limited feedback on fine-grained visual information. To address this, we introduce an efficient teacher-based segment-level reward that leverages privileged visual information and token-constrained scoring to assess the accuracy and richness of event descriptions.
Finally, a binary multi-criteria degeneration reward encourages well-structured descriptions while penalizing repetition and degeneration loops. 

To demonstrate the effectiveness of our method, we evaluate the utility of its generated event-driven descriptions across diverse temporal grounding tasks, including moment retrieval, highlight detection, and event localization on five challenging benchmarks. Despite evaluation under query-blind settings, our method achieves strong downstream grounding performance, outperforming existing text-to-localization approaches and on par with video-to-localization methods, demonstrating that query-agnostic event-based captions can serve as effective, reusable textual representations. Further analyses demonstrate improvements in event coverage, temporal structure, and description redundancy. Specifically, our 4B model improves R1@0.5 over the baseline by 14.3, 10.5, and 2.3 percentage points on QVHighlights, Charades-STA, and TVGBench, respectively, achieving 63.8, 38.3, and 22.1. Moreover, it achieves 40.0 R1@0.5 on ActivityNet Captions and 21.2 on TACoS, demonstrating generalization across diverse and large-scale temporal grounding benchmarks. Beyond temporal localization, our method produces more human-like event-duration distributions while substantially reducing repetition in generated descriptions.

\section{Related Work}
To put our work in context, we briefly review the relevant work here. Early approaches to dense video captioning followed a localize-then-describe paradigm, identifying temporal events before generating corresponding descriptions~\cite{krishna2017dense,zhou2018end,li2018jointly,mun2019streamlined,wang2020event}. Subsequent methods explored end-to-end frameworks that jointly localize and describe events~\cite{wang2021end,wang2023learning}. More recently, large language models and instruction-tuned vision-language models have been adapted for video captioning and temporal understanding~\cite{maaz2024video,qian2024momentor,huang2024vtimellm,ren2024timechat,taprompting,qu2024chatvtg,lita,zengtimesuite}. Despite these advances, existing approaches largely rely on curated instruction-response data which can limit generalization and contribute to catastrophic forgetting~\cite{mueller2024multi,chen2024coin}. In contrast, SegDetail employs a decoupled reinforcement learning framework to generate query-agnostic, event-driven descriptions by combining sparse temporal annotations with fine-grained feedback from a self-teacher equipped with privileged visual information. The closest work to ours is recent CapRL++~\cite{yang2026caprl++}, which extends their question-answering-based reward design from image captioning to video captioning. However, CapRL++ relies on substantially larger training datasets, including LLaVA-Video-178K~\cite{zhang2024llava} and VideoQA-20K~\cite{yang2026caprl++}, whereas SegDetail achieves stronger temporal grounding performance using only approximately 2.5K training videos.
\section{Method}
\label{sec:formatting}

Given an untrimmed video $V=\{x_1,\ldots,x_T\}$ of duration $D$, our goal is to train a policy $\pi_\theta$ to generate a structured, timestamped description $o$ that decomposes the video into coherent visual events while preserving fine-grained spatial and temporal details. The description is generated in a query-blind fashion and serves as a self-contained representation of the video. To this end, we propose \textbf{SegDetail}, an on-policy reinforcement learning framework that trains small vision-language models to generate event-driven video captions. We next describe our decoupled policy optimization framework, followed by the design of its three complementary reward functions.

\subsection{On-Policy Optimization for Event-Driven Descriptions} We optimize the video description policy $\pi_\theta$ using Group Relative Policy Optimization (GRPO)~\cite{shao2024deepseekmath}, which eliminates the need for a separate learned value function. For each input video $V$, the policy generates $n$ candidate event-driven descriptions $\{o_i\}_{i=1}^{n}$ without access to localization queries. Each rollout $o_i$ receives a scalar reward $r(o_i)$, yielding $\{r(o_i)\}_{i=1}^{n}$. The reward combines text-based temporal localization, segment-level visual verification, and degeneration control. GRPO computes the advantage of each rollout relative to other descriptions generated for the same video: \begin{equation} A_i = \frac{r(o_i)-\mu_n} {\sigma_n+\epsilon}, \label{eq:grpo_advantage} \end{equation} where $\mu_n$ and $\sigma_n$ denote the mean and standard deviation of the $n$ rollout rewards, respectively. The policy is updated using an importance-weighted, clipped objective: \begin{equation} \begin{aligned} \mathcal{J}_{\mathrm{GRPO}}(\theta) = \\ \mathbb{E}\Bigg[ \frac{1}{n}\sum_{i=1}^{n} \frac{1}{|o_i|}\sum_{t=1}^{|o_i|} \min\Big( &\rho_{i,t}  A_i, &\operatorname{clip}(\rho_{i,t}, 1-\delta,1+\delta)A_i \Big) \Bigg], \end{aligned} \label{eq:grpo_objective} \end{equation} where $\rho_{i,t} = \frac{\pi_\theta(o_{i,t}\mid V,o_{i,<t})} {\pi_{\theta_{\mathrm{old}}}(o_{i,t}\mid V,o_{i,<t})}$ is the importance ratio between the current and old policies, and $\delta$ denotes the clipping threshold. KL regularization further constrains deviations from the reference policy (baseline model) $\pi_{\mathrm{ref}}$: \begin{equation} \max_\theta\; \mathcal{J}_{\mathrm{GRPO}}(\theta) -\beta_{\mathrm{KL}} D_{\mathrm{KL}}(\pi_\theta\|\pi_{\mathrm{ref}}). \label{eq:grpo_kl} \end{equation} This optimization encourages the policy to produce descriptions that achieve higher rewards relative to alternative rollouts of the same video. We next describe the three reward components used in SegDetail.

\subsection{Text-based Temporal Grounding and Rubric-Based Segment Verification}

To address the challenges described above, we design a two-step process. First, given a video, the policy generates $n$ rollouts in a query-blind manner. Next, three reward terms are computed for each candidate event-driven description $o_i$: a text-based temporal localization reward $r_{\text{text\_loc}}$ to encourage the model to generate event-driven descriptions, a description degeneration reward $r_{\text{degen}}$ to discourage the model from repeating and following the format, and a rubric-based detail reward $r_{\text{detail}}$ evaluated on up to $k$ randomly sampled segments. The overall reward is

\vspace{-5pt}

\begin{equation}
r(o_i) =
r_{\mathrm{txt\_loc}}(o_i)
+ \beta_{\mathrm{degen}} r_{\mathrm{degen}}(o_i)
+ \beta_{\mathrm{detail}} r_{\mathrm{detail}}(o_i).
\label{eq:total_reward}
\end{equation}

where $\beta_{\text{degen}}$ and $\beta_{\text{detail}}$ control the contributions of the corresponding reward terms. To filter out samples that contribute little to training signal, we exclude videos with zero mean temporal IoU after each epoch. We describe each reward component below.

\noindent\textbf{Text-based Temporal Localization Reward. }
To encourage the model to generate text segments aligned with visual events, we use a temporal localization reward from textual descriptions. This reward guides the policy to produce event-aware descriptions from which relevant time spans can be identified. Queries in the training data are not always based on visual information. Nevertheless, because the policy generates descriptions without access to the query itself, organizing the video around visual events provides a general strategy for supporting localization.

Specifically, the policy $\pi$ generates descriptions without access to the localization query. Then, a text-only reward model receives the query and generated description $o_i$ and predicts a temporal span $[\hat{t}_s,\hat{t}_e]$ for the query $q_l$. The temporal reward measures localization accuracy against the ground-truth interval $[t_s,t_e]$ using temporal intersection over union (tIoU)~\cite{yuan2021closer,wang2025timer1}. The IoU is calculated with: 
\[
\begin{aligned}
\operatorname{IoU}_i
&=
\frac{
\left|[t_s,t_e]\cap[\hat{t}_s,\hat{t}_e]\right|
}{
\left|[t_s,t_e]\cup[\hat{t}_s,\hat{t}_e]\right|
}.
\end{aligned}
\]
where $|\cdot|$ denotes the duration of an interval. We further grade the IoU using the start- and end-boundary errors~\cite{wang2025timer1}:
\begin{equation}
\begin{aligned}
r_{\mathrm{txt\_loc}}(o_i)
&= \operatorname{tIoU}_i
\max\left(0,1-\frac{|t_s-\hat t_s|}{D}\right)\\
&\quad \cdot
\max\left(0,1-\frac{|t_e-\hat t_e|}{D}\right),
\end{aligned}
\label{eq:txt_loc_reward}
\end{equation}
where $D$ is the video duration. This reward favors predictions that overlap with the ground-truth interval and have accurate and tighter boundaries.

\noindent\textbf{Teacher-based Rubrics Reward with Constrained Score Expectation. }
While the temporal localization reward encourages timestamped descriptions of visual events, it may not provide sufficient supervision for fine-grained visual details, potentially leading to omissions or hallucinations. This challenge is further compounded by sparse temporal grounding annotations, typically limited to a single query per video. To encourage detailed and visually grounded descriptions, we introduce a rubric-based reward using a teacher model with privileged access to visual information.

Specifically, we sample up to $n_{\mathrm{segs}}$ segments from each generated description $o_i$. For each sampled segment, the teacher receives its description, frames from the corresponding video interval, and rubrics for evaluating visual details. The teacher then assigns a score for each applicable rubric, providing fine-grained feedback on the accuracy and informativeness of the description. 

To enable a small teacher model to evaluate visual details independently, we use a separate call for each applicable rubric within a segment.
The teacher's output is constrained to a single token representing one
of three scores: $0$, $1$, or $2$. The probabilities of these scores are
then used to calculate the expected reward for each rubric.
For segment $j$ and rubric $i$, the expected score is
\[
s_{ji} =
\frac{\sum_{c=0}^{2} c\,p_{ji}(c)}
     {\sum_{c=0}^{2} p_{ji}(c)},
\]
where $p_{ji}(c)$ is the teacher's next-token probability for score $c$.
We average the normalized scores over the applicable rubrics and the
sampled segments to obtain the detail reward:
\[
r_{\mathrm{detail}} =
\frac{1}{K}\sum_{j=1}^{K}
\frac{1}{|\mathcal{R}_j|}
\sum_{i\in\mathcal{R}_j}\frac{s_{ji}}{2},
\]
where $K\leq k$ is the number of scored segments and $\mathcal{R}_j$ is the set of applicable rubrics for segment $j$. The segment rubrics evaluate visual details such as objects, actions, attributes, counts, on-screen text, entity names, and temporal and
spatial relationships. 

Evaluating each rubric independently requires up to $n_{\mathrm{seg}}k$ teacher calls, where $k$ is the number of applicable rubrics per segment. To reduce computational overhead, we use a vLLM to cache and reuse shared prompts and segment frames across rubric calls. We further reduce the number of calls by applying simple heuristics to select only relevant rubrics for each segment. Additional details on the rubrics and their selection are provided in the supplementary material.

\noindent\textbf{Description Degeneration Reward. }
Degeneration is a major challenge, especially in small models, that leads to repetitive and poorly structured text captions. To mitigate this issue, we introduce a binary degeneration reward $r_{\mathrm{degen}}(o_i)$ for each generated description $o_i$. The reward encourages non-repetition and structural validity. To discourage near-duplicate segments, we require the pairwise word-set Jaccard similarity to remain below a threshold $\tau_{\mathrm{seg}}$. This check is applied to pairs in which at least one segment contains four or more distinct words. We also require the 8-gram repetition rate over the concatenated segment descriptions to remain below a threshold $\tau_8$.

The structural-validity component requires the description to terminate with an end-of-sequence token, contain at least one timestamped segment with no preceding text, and use the standard timestamp format for every segment. It also requires the latest segment end time to remain within an allowed slack of the video duration. The resulting binary reward is 
\vspace{-10pt}
\begin{equation} 
r_{\mathrm{degen}}(s) = \begin{cases} 0, & \neg V(o_i),\\ 0, & \displaystyle\max_{(i,j)\in\mathcal{P}(s)} J(W_i,W_j) \geq \tau_{\mathrm{seg}},\\ 0, & R_8(o_i) \geq \tau_8,\\ 1, & \text{otherwise}, \end{cases} \end{equation}
where $V(o_i)$ denotes the structural-validity conditions, $W_i$ is the set of words in segment $i$, $\mathcal{P}(o_i)$ is the set of segment pairs in which at least one segment has four or more distinct words, and $R_8(o_i)$ is the 8-gram repetition rate. If $\mathcal{P}(o_i)$ is empty, the Jaccard condition is satisfied.

\section{Results}
In this section, we evaluate the effectiveness of our method by assessing the utility of event-driven captions across temporal grounding tasks. We further analyze the generated captions in terms of event coverage, temporal structure, and repetition, and conduct ablation studies to assess the contributions of the proposed reward components.

\begin{table*}[t]
\centering
\caption{\textbf{Zero-shot temporal grounding comparison across three benchmarks.} Video-to-Localization methods predict temporal boundaries directly from video, while Text-to-Localization methods localize queries from generated descriptions. $^\star$ denotes methods evaluated by us under identical settings using the same text-only reader. Bold indicates the best results within the same-reader block, while underlining indicates the best overall results. $^\dagger$ CapRL++ is trained on much larger LLaVA-Video-178K~\cite{zhang2024llava} and VideoQA-20K~\cite{yang2026caprl++} datasets. }
\label{tab:main_results}
\vspace{-10pt}
\resizebox{\textwidth}{!}{%
\begin{tabular}{clcccccccccc}
\toprule
 & Method & Size
 & \multicolumn{3}{c}{QVHighlights~\cite{lei2021detecting}}
 & \multicolumn{3}{c}{Charades-STA~\cite{gao2017tall}}
 & \multicolumn{3}{c}{TVGBench~\cite{wang2025timer1}} \\
\cmidrule(lr){4-6}
\cmidrule(lr){7-9}
\cmidrule(lr){10-12}
 & & & R1@0.3 & R1@0.5 & R1@0.7
 & R1@0.3 & R1@0.5 & R1@0.7
 & R1@0.3 & R1@0.5 & R1@0.7 \\
\midrule

\multicolumn{12}{l}{\textit{Video-to-Localization}} \\
\midrule

 & GPT-4o~\cite{gpt4o}
 & -- & -- & -- & -- & 51.6 & 27.9 & 11.7 & -- & -- & -- \\

 & Gemini-2.5-Pro~\cite{comanici2025gemini25pushingfrontier}
 & -- & -- & -- & -- & 53.9 & 25.5 & 8.8 & -- & -- & -- \\

 & Gemini-2.5-Flash~\cite{comanici2025gemini25pushingfrontier}
 & -- & 76.9 & 62.6 & 46.7 & -- & -- & -- & -- & -- & -- \\

\midrule

\multirow{7}{*}{\rotatebox[origin=c]{90}{ SFT}}

 & MiMo-VL~\cite{mimovl}
 & 7B & 59.6 & 43.3 & 24.7 & -- & -- & -- & -- & -- & -- \\

 & ChatVTG~\cite{qu2024chatvtg}
 & 7B & -- & -- & -- & 52.7 & 33.0 & 15.9 & -- & -- & -- \\

 & TimeChat~\cite{ren2024timechat}
 & 7B & -- & 8.32 & 4.26 & -- & 32.2 & 13.4 & 22.4 & 11.9 & 5.3 \\

 & HawkEye~\cite{wang2024hawkeye}
 & 7B & -- & -- & -- & 50.6 & 31.4 & 14.5 & -- & -- & -- \\

 & VTimeLLM~\cite{huang2024vtimellm}
 & 7B & -- & 26.1 & 11.1 & 51.0 & 27.5 & 11.4 & -- & -- & -- \\

 & TimeSuite~\cite{zeng2025timesuite}
 & 7B & -- & 12.3 & 9.16 & 69.9 & 48.7 & 24.0 & 31.1 & 18.0 & 8.9 \\

 & TRACE~\cite{guo2024trace}
 & 7B & -- & -- & -- & -- & 40.3 & 19.4 & 37.0 & 25.5 & 14.6 \\

\midrule
\multicolumn{12}{l}{\textit{Text-to-Localization}} \\
\midrule

 & Moment-GPT~\cite{momentgpt}
 & 7B+ & -- & 58.9 & 38.6 & 58.2 & 38.4 & 21.6 & -- & -- & -- \\

\cmidrule(lr){2-12}

\multirow{7}{*}{\rotatebox[origin=c]{90}{ RL-trained}}
 & Time-R1$^\star$~\cite{wang2025timer1}
 & 3B & 52.5 & 37.9 & 21.8 & 41.0 & 18.4 & 7.6 & 26.4 & 14.0 & 7.6 \\
 
 & TaRO$^\star$~\cite{zheng2026TaRO}
 & 3B & 45.1 & 32.7 & 19.3 & 44.5 & 19.5 & 9.1 & 25.1 & 12.9 & 5.5 \\
 & CapRL++$^\star$ $\dagger$ \cite{yang2026caprl++}& 4B & 69.7 & 56.5 & 40.7 & 51.9 & 24.4 & 9.7 & 30.1 & 19.1 & 8.6 \\
 
 \cmidrule(lr){2-12}
 & Baseline$^\star$~\cite{qwen3vl}
 & 2B & 41.0 & 28.5 & 17.7 & 49.1 & 24.7 & 11.7 & 29.1 & 15.9 & 8.4 \\

 & Ours$^\star$
 & 2B & 70.6 & 55.4 & 39.5 & 61.4 & 38.4 & 18.8 & 37.4 & 23.8 & 11.5 \\

 & Baseline$^\star$~\cite{qwen3vl}
 & 4B & 60.6 & 49.5 & 36.3 & 52.6 & 27.8 & 12.4 & 31.4 & 19.8 & 8.6 \\

 & Ours-4B$^\star$
 & 4B & 78.2 & 63.8 & 49.1 & 61.7 & 38.3 & 20.0 & 36.1 & 22.1 & 13.1 \\

\bottomrule
\end{tabular}%
}
\vspace{-15pt}
\end{table*}

\noindent \textbf{Experimental Setup. }
We use Qwen3-VL-2B-Instruct and Qwen3-VL-4B-Instruct~\cite{qwen3vl}. We train for three epochs using LoRA with rank 128 and alpha 256, applied to the language model's
linear layers. We use a constant learning rate of $1 \times 10^{-5}$ and a batch size of 16 videos, generating eight summaries per clip. We use $\beta_{\text{degen}}, \beta_{\text{detail}}=0.2$. During training, videos are sampled at 2\,fps with at most 128 frames.  We train on the TimeRFT data~\cite{wang2025timer1}, which contains samples from YT-Temporal~\cite{zellers2022merlotreserve}, DiDeMo~\cite{didemo}, QuerYD~\cite{oncescu2021querydvideodatasethighquality}, InternVid~\cite{wang2023internvid}, and HowTo100M~\cite{miech2019howto100m}. We adopt a simple filtering strategy that excludes videos with zero mean temporal IoU after each epoch, reducing the training set from 2,491 to 2,257 samples

For a fair comparison, we generate timestamped descriptions using the
same settings across the evaluated models: videos are sampled at
2\,fps with at most 768 frames, and summaries are generated greedily
with a maximum of 1,024 tokens. To keep results comparable across models, we use a fixed text-only model (Qwen-3.6-35A3-FP8 with 8 bit cache, served via vLLM) which predicts a temporal interval from each summary and query. Where relevant, we also report the most comparable numbers from prior work, noting that their evaluation settings may differ.
We evaluate on five datasets: TVGBench~\cite{wang2025timer1}
(462 videos and 800 queries), a multi-source benchmark for temporal
video grounding; QVHighlights~\cite{lei2021detecting} (1,519 validation
videos), which tests query-based moment retrieval and highlight
detection; Charades-STA~\cite{gao2017tall} (1,334 test videos), which
focuses on grounding descriptions of indoor activities; ActivityNet
Captions~\cite{krishna2017dense} (4,885 val\_2 videos), which contains
temporally annotated descriptions of diverse activities; and
TACoS~\cite{regneri2013tacos} (25 test videos), which tests
fine-grained grounding in long cooking videos. 
Following standard practice in video temporal grounding, we report
R1@$m$ for $m \in \{0.3, 0.5, 0.7\}$ and mean
intersection-over-union (mIoU). R1@$m$ is the percentage of queries
for which the predicted interval has an IoU of at least $m$ with the
ground-truth interval. For QVHighlights, which can provide multiple
reference intervals per query, we use the highest IoU. 

\subsection{Temporal Localization with Event-driven Video Descriptions}
To evaluate the effectiveness of our method in generating informative, event-driven video descriptions, we first assess their utility for downstream video temporal grounding (VTG). Accurate localization from a video description requires two complementary properties: 1) comprehensive event coverage, ensuring that relevant events and their temporal boundaries are captured, and 2) sufficient event-specific detail, enabling a text-only model to distinguish the target event from other visually or semantically similar events. We therefore evaluate whether our query-agnostic descriptions preserve enough temporal and visual information to localize previously unseen queries without accessing the original video. We compare our method against both summary-to-localization approaches, where a text-only model predicts temporal boundaries from generated descriptions, and video-to-localization approaches, which directly ground queries in the video.

\begin{table}
\centering
\caption{\textbf{Zero-shot description-to-localization performance on TACoS~\cite{regneri2013tacos}.} All methods are evaluated under identical settings using the same text-only reader for localization from text.}
\label{tab:tacos}
\vspace{-5pt}
\resizebox{\linewidth}{!}{%
\begin{tabular}{lccccc}
\toprule
Method & Size & R1@0.3 & R1@0.5 & R1@0.7 & mIoU \\
\midrule
Time-R1~\cite{wang2025timer1} & 3B & 11.6 & 4.0  & 0.7  & 8.6  \\
TaRO                          & 3B & 10.4 & 3.3  & 1.3  & 7.8  \\
 CapRL++ & 4B & 14.4 & 8.6 & 3.9 & 10.7 \\
\midrule
Baseline           & 2B & 8.4  & 4.2  & 2.4  & 7.3  \\

\textbf{Ours}                 & 2B & 27.5   & 17.1   & 9.4 & 19.2 \\
\midrule

Baseline           & 4B & 19.6 & 13.6 & 6.8  & 14.1 \\
\textbf{Ours-4B}              & 4B & \textbf{34.7} & \textbf{21.2} & \textbf{11.3} & \textbf{23.6} \\
\bottomrule
\end{tabular}}
\vspace{-15pt}
\end{table}

\noindent \textbf{Generalization Across Temporal Grounding Benchmarks. }
Table~\ref{tab:main_results} presents the zero-shot temporal grounding results across three benchmarks: QVHighlights, Charades-STA, and TVGBench. We make three key observations. 
First, \emph{our method consistently improves the localization utility of generated video descriptions}. On QVHighlights, our 2B model improves R1@0.5 from 28.5 to 55.4 over its base model, while our 4B model achieves 63.8. Under the same evaluation settings, both our models also substantially outperform Time-R1 and TaRO, which are trained for video temporal grounding and incorporate video descriptions into their reasoning processes. 
Second, \emph{our method outperforms CapRL++, an RL-based approach for video captioning} that uses video question-answer as reward, across all three benchmarks. On QVHighlights, our 4B model achieves 63.8 R1@0.5 compared with 56.5 for CapRL++, despite CapRL++ being trained on much larger datasets (LLaVA-Video-178K\cite{zhang2024llava} and CapRL-Video-QA-20K). 
Third, \emph{our query-agnostic descriptions achieve competitive performance against methods that directly localize queries from video}. Notably, our 4B model achieves an R1@0.5 score of 63.8 on QVHighlights, surpassing the direct localization performance of the much larger Gemini-2.5-Flash (62.6) and MiMo-VL-7B (43.3), despite relying entirely on textual descriptions at localization time.
Together, these results demonstrate the effectiveness of our method in generating informative, temporally grounded video descriptions that support accurate downstream localization without requiring access to the original video.

\noindent \textbf{Generalization to Large-Scale ActivityNet Captions.}
We further evaluate our method on ActivityNet Captions (val\_2), a large-scale benchmark comprising 17,031 temporally annotated event descriptions across 4,885 videos. Since each query corresponds to a temporally localized event, this benchmark provides a suitable setting for assessing whether our event-driven descriptions preserve sufficient information for accurate event-level grounding. As shown in Table~\ref{tab:anet_cmp}, our method consistently outperforms the evaluated baselines. Notably, our 2B model achieves 35.6 R1@0.5, surpassing both the larger 4B base model (31.1) and Time-R1 (27.3), while our 4B model further improves performance to 40.0. Compared with CapRL++, our 4B model achieves an 8.6 percentage-point improvement in R1@0.5. These results further demonstrate the effectiveness of our method, showing that the generated event-driven descriptions preserve both relevant events and sufficiently discriminative details to support accurate temporal grounding at scale.

\begin{table}
\centering
\caption{\textbf{Zero-shot performance comparison on ActivityNet Captions~\cite{krishna2017dense}.} \textcolor{gray}{Gray} color indicates finetuning on ActivityNet, Black is for zero-shot settings.}
\label{tab:anet_cmp}
\resizebox{\columnwidth}{!}{%
\setlength{\tabcolsep}{5pt}
\begin{tabular}{lcccc}
\toprule
Method & Size & R1@0.3 & R1@0.5 & R1@0.7 \\
\midrule
\textcolor{gray}{ChatVTG~\cite{qu2024chatvtg}} & \textcolor{gray}{7B} & \textcolor{gray}{40.7} & \textcolor{gray}{22.5} & \textcolor{gray}{9.4} \\
\textcolor{gray}{TimeChat~\cite{ren2024timechat}} & \textcolor{gray}{7B} & \textcolor{gray}{36.2} & \textcolor{gray}{20.2} & \textcolor{gray}{9.5} \\
\textcolor{gray}{HawkEye~\cite{wang2024hawkeye}} & \textcolor{gray}{7B} & \textcolor{gray}{49.1} & \textcolor{gray}{29.3} & \textcolor{gray}{10.7} \\
\textcolor{gray}{VTimeLLM~\cite{huang2024vtimellm}} & \textcolor{gray}{7B} & \textcolor{gray}{44.0} & \textcolor{gray}{27.8} & \textcolor{gray}{14.3} \\
\textcolor{gray}{TimeSuite~\cite{zengtimesuite}} & \textcolor{gray}{7B} & \textcolor{gray}{--} & \textcolor{gray}{16.6} & \textcolor{gray}{9.28} \\
\midrule
\multicolumn{5}{l}{\textit{Text-to-Localization}}  \\
\midrule

Time-R1~\cite{wang2025timer1}      & 3B & 42.8   & 27.3   & 13.9  \\
TaRO                               & 3B & 37.9   & 23.7   & 12.6   \\
CapRL++ & 4B & 45.4 & 31.4 & 19.2 \\
\midrule
Baseline                & 2B & 39.2   & 25.3   & 14.6  \\
Ours-2B                             & 2B & 52.1   & 35.6   & 21.5 \\
\midrule
Baseline                & 4B & 45.6   & 31.1   & 19.4  \\
\textbf{Ours-4B}            & 4B & \textbf{56.2}   & \textbf{40.0}   & \textbf{25.3}   \\
\bottomrule
\end{tabular}%
}
\vspace{-10pt}
\end{table}

\noindent \textbf{Localization of Fine-Grained Events in Long Videos.}
We further evaluate our method on TACoS~\cite{regneri2013tacos}, a challenging benchmark comprising long cooking videos with fine-grained temporal annotations. Unlike shorter videos, TACoS contains sequences of closely related and often repetitive actions, requiring descriptions to capture individual events with sufficient detail to distinguish between similar moments. As shown in Table~\ref{tab:tacos}, our method achieves the best performance across all metrics under zero-shot description-to-localization evaluation settings. Our 4B model achieves 21.2 R1@0.5 and 23.6 mIoU, improving over the Qwen3-VL-4B baseline by 7.6 and 9.5 percentage points, respectively. Notably, even our 2B model outperforms the larger 4B baseline across all metrics, achieving 17.1 R1@0.5 and 19.2 mIoU. Our method also substantially outperforms Time-R1, TaRO, and CapRL++, demonstrating its effectiveness across different training approaches. These results suggest that our event-driven descriptions better preserve fine-grained temporal structure and discriminative visual details compared with other methods, enabling accurate localization of closely related events in long videos.

\begin{table}
\centering
\caption{\textbf{Zero-shot moment retrieval and highlight detection on QVHighlights val.} V2L denotes direct video-to-localization, while T2L denotes localization from generated textual descriptions.}
\vspace{-5pt}
\label{tab:qvh_highlight}
\resizebox{\columnwidth}{!}{%
\begin{tabular}{llcccc}
\toprule
Method & Pipeline & R1@0.7 & mAP@0.5 & mAP@avg & HIT@1 \\
\midrule
TimeChat~\cite{ren2024timechat} (7B) & V2L & -- & -- & -- & 23.9 \\
VTG-LLM~\cite{guo2024vtgllm} (7B) & V2L & -- & -- & -- & 33.5 \\
TRACE~\cite{guo2024trace} (7B) & V2L & -- & -- & -- & 42.7 \\
Moment-GPT~\cite{momentgpt} (7B+) & T2L & 38.6 & \textbf{55.7} & 35.9 & 60.3 \\
\midrule
Qwen3-VL~\cite{qwen3vl} (2B) & T2L & 17.7 & -- & -- & -- \\
Ours (2B) & T2L & 39.5 & 47.0 & 30.9 & 55.2 \\
Qwen3-VL~\cite{qwen3vl} (4B) & T2L & 36.3 & 41.0 & 28.6 & 52.3 \\
\textbf{Ours (4B)} & T2L & \textbf{49.1} & 54.3 & \textbf{38.5} & \textbf{61.9} \\
\bottomrule
\end{tabular}%
}
\vspace{-15pt}
\end{table}

\subsection{Highlight detection and Event Quality}

Beyond downstream temporal grounding, we investigate whether our method identifies meaningful events and captures their temporal structure in generated video descriptions. Specifically, we evaluate two complementary aspects: (i) event coverage and temporal alignment, measuring how well the generated segments correspond to annotated events, and (ii) highlight detection, assessing whether the descriptions preserve salient moments in the video.
\noindent \textbf{Highlight Detection.}
We first investigate whether our event-driven descriptions capture salient moments in videos using QVHighlights~\cite{lei2021detecting}. We follow the standard evaluation protocol without additional model calls: a text-only model predicts a single temporal interval for each query, which is used for both moment retrieval and highlight detection. For moment retrieval, we report mAP@0.5 and average mAP over IoU thresholds from 0.5 to 0.95. Since QVHighlights may contain multiple ground-truth moments per query, our single-span prediction limits the achievable average precision. For highlight detection, we rank 2-second clips by their proximity to the predicted interval's center and compute HIT@1 using the standard saliency annotations~\cite{lei2021detecting}. As shown in Table~\ref{tab:qvh_highlight}, our 4B model achieves the highest HIT@1 of 61.9 among the evaluated methods, surpassing Moment-GPT~\cite{momentgpt} (60.3) and TRACE~\cite{guo2024trace} (42.7). It also achieves the highest average mAP of 38.5, compared with 35.9 for Moment-GPT~\cite{momentgpt} and 28.6 for the Qwen3-VL-4B~\cite{qwen3vl} baseline. Notably, our 2B model achieves 55.2 HIT@1, outperforming the larger 4B baseline (52.3). These results demonstrate that our query-agnostic descriptions preserve information about salient video events, enabling accurate moment retrieval and highlight identification using only their textual representations.

\begin{table}
\centering
\caption{Event localization on ActivityNet Captions (val\_2 set). Recall, precision and F1 are averaged over tIoU $\in \{0.3, 0.5, 0.7, 0.9\}$. Methods in gray are trained on ActivityNet Captions~\cite{taprompting}; all other methods are zero-shot and reproduced under same settings.}
\label{tab:event_loc_anet}
\vspace{-5pt}
\setlength{\tabcolsep}{8pt}
\begin{tabular}{llccc}
\toprule
Method & Size & R & P & F1 \\
\midrule
\multicolumn{5}{l}{\textit{\textcolor{gray}{Trained on ActivityNet Captions}}} \\
\midrule
\textcolor{gray}{TimeChat~\cite{ren2024timechat}}         & \textcolor{gray}{7B}  & \textcolor{gray}{23.8} & \textcolor{gray}{29.4} & \textcolor{gray}{26.3} \\
\textcolor{gray}{LITA~\cite{lita}}                 & \textcolor{gray}{13B} & \textcolor{gray}{37.0} & \textcolor{gray}{36.6} & \textcolor{gray}{36.8} \\
\textcolor{gray}{VTimeLLM~\cite{huang2024vtimellm}}         & \textcolor{gray}{7B}  & \textcolor{gray}{34.5} & \textcolor{gray}{43.7} & \textcolor{gray}{39.8} \\
\textcolor{gray}{TA-Prompting~\cite{taprompting}}  & \textcolor{gray}{7B}  & \textcolor{gray}{37.9} & \textcolor{gray}{43.9} & \textcolor{gray}{40.7} \\
\midrule
\multicolumn{5}{l}{\textit{Zero-shot}} \\
\midrule
TaRO~\cite{zheng2026TaRO}       & 3B & 25.2 & 14.1 & 18.1 \\
Time-R1~\cite{wang2025timer1}  & 3B & 33.7 & 28.5 & 30.8 \\
 Qwen3-VL & 4B & 25.4 & 14.9 & 18.8 \\
\textbf{Ours}          & 4B & \textbf{40.0} & {29.6} & {34.0} \\
\bottomrule
\end{tabular}
\end{table}

\noindent \textbf{Event Coverage and Temporal Alignment.}
Further, we evaluate event localization on ActivityNet Captions by treating the timestamped segments in each generated description as event proposals and matching them against ground-truth event annotations. As shown in Table~\ref{tab:event_loc_anet}, our method achieves 40.0\% average event recall and 34.0\% F1 under zero-shot settings, outperforming Time-R1 and TaRO. Notably, our method also achieves higher event recall than the evaluated models trained directly on ActivityNet Captions. At a temporal IoU threshold of 0.3, our descriptions recover 80\% of annotated events. These results suggest that our method effectively identifies meaningful event intervals and captures a substantial proportion of the video's temporal structure. The relatively lower precision may reflect the finer granularity of our generated segments compared with the dataset annotations.

\subsection{Analysis and Ablations}
\noindent \textbf{Direct Video Localization.}
We investigate whether our method also improves the model's ability to localize a query directly from video, despite not being trained with a direct localization objective. Table~\ref{tab:video_vs_summary} compares our model with the base model under both direct video localization and summary-to-localization on TVGBench. For direct localization, our method improves R@0.3 from 34.0 to 39.1, R@0.5 from 21.6 to 25.0, and mIoU from 23.7 to 26.7. These results show that our method improves direct video localization even without training on this objective.
  \begin{table}
  \centering\footnotesize
  
    \caption{Our method also improves direct localization  capability of the model despite not being trained on it.}
    \vspace{-10pt}
    \label{tab:video_vs_summary}
    \resizebox{0.48\textwidth}{!}{%
    \begin{tabular}{@{}lcccccc@{}}\toprule
     & \multicolumn{3}{c}{Video$\rightarrow$Loc} & \multicolumn{3}{c}{Text$\rightarrow$Loc (35B)} \\
    \cmidrule(lr){2-4}\cmidrule(l){5-7}
    Model & mIoU & R@0.3 & R@0.5 & mIoU & R@0.3 & R@0.5 \\\midrule
    Base                 & 23.7 & 34.0 & 21.6 & 20.2 & 29.1 & 15.9 \\
    Ours             & 26.7 & 39.1 & 25.0 & 25.8 & 37.4 & 23.8 \\
    \bottomrule
    \end{tabular}}
    \vspace{-10pt}
    \end{table}

\begin{figure}
    \centering
    \includegraphics[width=1\linewidth]{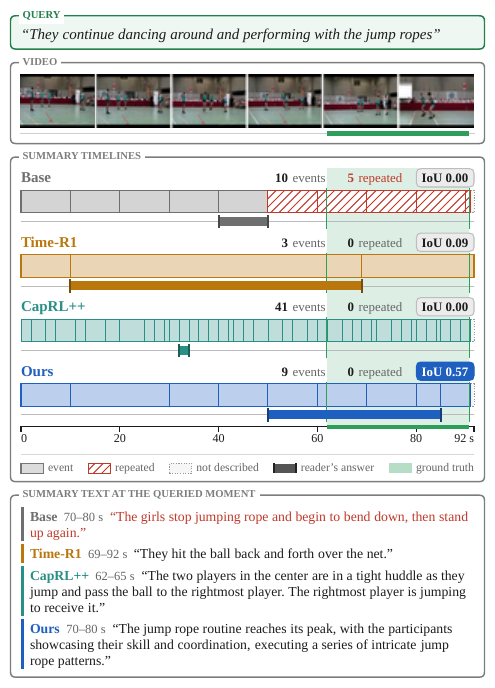}
    \vspace{-15pt}
    \caption{\textbf{Qualitative comparison of event-driven video descriptions.}
    }
    \label{fig:qualitative_analysis}
    \vspace{-20pt}
\end{figure}

\begin{figure}
    \centering
    \includegraphics[width=1\linewidth]{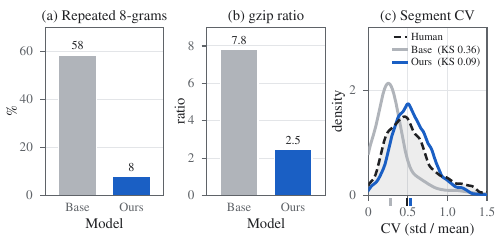}
    \vspace{-20pt}
    \caption{\textbf{Analysis of description degeneration and temporal structure on ActivityNet Captions.} Comparison of the base model and ours using (a) repeated 8-grams (Rep8) and (b) gzip compression ratio, where higher values indicate greater textual redundancy (c) Coefficient of variation (CV) of event segment durations, showing that our method more closely matches human annotations (KS distance: 0.09 vs. 0.36 for the base model). Ticks indicate medians.}
    \label{fig:analysis_degen}
    \vspace{-10pt}
\end{figure}

\noindent \textbf{Analysis of Caption Degeneration.}
We further analyze the quality of generated event-driven descriptions on ActivityNet Captions (val\_2), comparing our method with the base model. As shown in Fig.~\ref{fig:analysis_degen}, we measure textual repetition using two metrics: repeated 8-grams (Rep8), which quantifies the frequency of repeated eight-token sequences, and the gzip compression ratio, where higher values indicate greater textual redundancy. Our method reduces repetition under both metrics, producing more diverse and less redundant descriptions. Beyond textual repetition, we examine the temporal structure of generated events using the coefficient of variation (CV) of segment durations within each description. Notably, our method produces a distribution of segment-length variation substantially closer to human annotations, reducing the Kolmogorov-Smirnov (KS) distance from 0.36 to 0.09. These results suggest that our method not only mitigates repetitive generation but also captures more natural variation in event durations, producing descriptions with temporal structure more closely aligned with human annotations.

\noindent \textbf{Contribution of Individual Reward Components.}
We investigate the contribution of each reward component to temporal localization performance and description degeneration. As shown in Table~\ref{tab:reward_terms}, introducing the temporal localization reward improves mIoU from 20.0 to 23.8 and R@0.5 from 14.7 to 19.6 over the base model, demonstrating the importance of task-driven supervision. Adding the segment-detail reward further improves mIoU to 25.5 and R@0.5 to 22.9, achieving the highest localization performance across all evaluated metrics. However, this comes at the cost of increased textual repetition, with the 8-gram repetition rate rising from 14.6\% to 23.9\%. Incorporating the format reward substantially reduces repetition to 6.7\%, while largely preserving localization performance (25.0 vs. 25.5 mIoU and 22.2 vs. 22.9 R@0.5). Notably, combining the format and segment-detail rewards without temporal localization supervision yields only 18.0 mIoU, highlighting the importance of the localization reward in guiding the generation of useful event-driven descriptions. Together, these results demonstrate the complementary roles of the three rewards in balancing temporal localization accuracy, descriptive detail, and generation stability.
Additional ablation studies are provided in the supplementary material.

\begin{table}\centering
\footnotesize
\caption{Reward-term ablation (Qwen3-VL-2B, epoch 1) on a subset of TVGBench. Rep: summaries with a near-duplicate segment (\%); R8: mean 8-gram repetition rate (\%).}
\vspace{-10pt}
\label{tab:reward_terms}
 \resizebox{\linewidth}{!}{%
  \begin{tabular}{@{}cccccccc@{}}\toprule
  tIoU & Format & SegDetail & mIoU & R@0.3 & R@0.5 & R@0.7 & R8$\downarrow$ \\\midrule
  \xmark & \xmark & \xmark & 20.0 & 29.3 & 14.7 & 7.8  & 52.8 \\
  \xmark & \cmark & \cmark & 18.0 & 26.7 & 10.9 & 3.6  & 0.0 \\
  \cmark & \xmark & \xmark & 23.8 & 35.3 & 19.6 & 8.9  & 14.6 \\
  \cmark & \cmark & \xmark & 23.6 & 33.7 & 21.2 & 10.4 & 19.7 \\
  \cmark & \xmark & \cmark & \textbf{25.5} & \textbf{37.0} & \textbf{22.9} & \textbf{12.0} & 23.9 \\
  \cmark & \cmark & \cmark & 25.0 & 36.2 & 22.2 & 11.6 & \textbf{6.7} \\\bottomrule
  \end{tabular}}
  \vspace{-15pt}
\end{table}

\section{Conclusion}
In this work, we presented SegDetail, a decoupled reinforcement learning framework that trains small vision-language models to generate informative, temporally grounded, and query-agnostic event-driven video descriptions. By combining sparse temporal grounding supervision, teacher-based segment-level visual verification, and degeneration control, our method encourages accurate event localization, fine-grained visual details, and coherent, non-repetitive descriptions. Experiments across five temporal grounding benchmarks demonstrate that these descriptions substantially improve downstream localization performance using only textual representations. These findings highlight the potential of reward-driven learning to produce reusable video representations that facilitate efficient retrieval and reasoning by language-based agents.
{
    \small
    \bibliographystyle{ieeenat_fullname}
    \bibliography{main,others}

@String(CVPR= {IEEE Conf. Comput. Vis. Pattern Recog.})

@String(ICCV= {Int. Conf. Comput. Vis.})

@String(ECCV= {Eur. Conf. Comput. Vis.})

@String(ICASSP=	{ICASSP})

@String(AAAI = {AAAI})

@String(CVPRW= {IEEE Conf. Comput. Vis. Pattern Recog. Worksh.})

@String(CVPR  = {CVPR})

@String(ICCV  = {ICCV})

@String(ECCV  = {ECCV})

@String(CVPRW= {CVPRW})

@inproceedings{yuan2021closer,
  title={A closer look at temporal sentence grounding in videos: Dataset and metric},
  author={Yuan, Yitian and Lan, Xiaohan and Wang, Xin and Chen, Long and Wang, Zhi and Zhu, Wenwu},
  booktitle={Proceedings of the 2nd international workshop on human-centric multimedia analysis},
  pages={13--21},
  year={2021}
}

@inproceedings{zheng2026TaRO,
title={Temporal-Aware Reasoning Optimization for Video Temporal Grounding},
author={Minghang Zheng and Zihao Yin and Yi Yang and Yuxin Peng and Yang Liu},
booktitle={Forty-third International Conference on Machine Learning},
year={2026},
url={https://openreview.net/forum?id=l3PTeygTS0}
}

@article{yang2026caprl++,
  title={CapRL++: Unified Reinforcement Learning with Verifiable Rewards for Dense Image and Video Captioning},
  author={Yang, Penghui and Xing, Long and Dong, Xiaoyi and Zang, Yuhang and Cao, Yuhang and Wang, Yibin and Zhou, Yujie and Bu, Jiazi and Liang, Jianze and Huang, Qidong and others},
  journal={arXiv preprint arXiv:2606.09393},
  year={2026}
}

@inproceedings{ren2024timechat,
  title={Timechat: A time-sensitive multimodal large language model for long video understanding},
  author={Ren, Shuhuai and Yao, Linli and Li, Shicheng and Sun, Xu and Hou, Lu},
  booktitle={2024 IEEE/CVF Conference on Computer Vision and Pattern Recognition (CVPR)},
  pages={14313--14323},
  year={2024},
  organization={IEEE}
}

@inproceedings{qu2024chatvtg,
  title={Chatvtg: Video temporal grounding via chat with video dialogue large language models},
  author={Qu, Mengxue and Chen, Xiaodong and Liu, Wu and Li, Alicia and Zhao, Yao},
  booktitle={2024 IEEE/CVF Conference on Computer Vision and Pattern Recognition Workshops (CVPRW)},
  pages={1847--1856},
  year={2024},
  organization={IEEE}
}

@article{lei2021detecting,
  title   = {QVHighlights: Detecting Moments and Highlights in Videos via Natural Language Queries},
  author  = {Jie Lei and Tamara L. Berg and Mohit Bansal},
  year    = {2021},
  journal = {arXiv preprint arXiv: 2107.09609}
}

@article{gao2017tall,
  title   = {TALL: Temporal Activity Localization via Language Query},
  author  = {Jiyang Gao and Chen Sun and Zhenheng Yang and Ram Nevatia},
  year    = {2017},
  journal = {arXiv preprint arXiv: 1705.02101}
}

@inproceedings{wang2025timer1,
  title     = {{Time-R1: Post-Training Large Vision Language Model
               for Temporal Video Grounding}},
  author    = {Wang, Ye and Wang, Ziheng and Xu, Boshen
               and Du, Yang and Lin, Kejun and Xiao, Zihan
               and Yue, Zihao and Ju, Jianzhong
               and Zhang, Liang and Yang, Dingyi
               and Fang, Xiangnan and He, Zewen
               and Luo, Zhenbo and Wang, Wenxuan
               and Lin, Junqi and Luan, Jian and Jin, Qin},
  booktitle = {Advances in Neural Information Processing Systems},
  volume    = {38},
  year      = {2025},
  url       = {https://proceedings.neurips.cc/paper_files/paper/2025/hash/7801b29c93b599b8d0c44138596bdeed-Abstract-Conference.html}
}

@inproceedings{krishna2017dense,
  title={Dense-captioning events in videos},
  author={Krishna, Ranjay and Hata, Kenji and Ren, Frederic and Fei-Fei, Li and Carlos Niebles, Juan},
  booktitle={Proceedings of the IEEE international conference on computer vision},
  pages={706--715},
  year={2017}
}

@article{wang2024hawkeye,
  title   = {HawkEye: Training Video-Text LLMs for Grounding Text in Videos},
  author  = {Yueqian Wang and Xiaojun Meng and Jianxin Liang and Yuxuan Wang and Qun Liu and Dongyan Zhao},
  year    = {2024},
  journal = {arXiv preprint arXiv: 2403.10228}
}

@article{gpt4o,
  title={GPT-4o System Card},
  author={{OpenAI}},
  journal={arXiv preprint arXiv:2410.21276},
  year={2024}
}

@article{mimovl,
  title={MiMo-VL Technical Report},
  author={{Core Team} and Yue, Zihao and Lin, Zhenru and Song, Yifan and Wang, Weikun and Ren, Shuhuai and Gu, Shuhao and Li, Shicheng and Li, Peidian and Zhao, Liang and others},
  journal={arXiv preprint arXiv:2506.03569},
  year={2025}
}

@article{qwen3vl,
  title={Qwen3-VL Technical Report},
  author={Bai, Shuai and Cai, Yuxuan and Chen, Ruizhe and Chen, Keqin and Chen, Xionghui and Cheng, Zesen and Deng, Lianghao and Ding, Wei and Gao, Chang and Ge, Chunjiang and others},
  journal={arXiv preprint arXiv:2511.21631},
  year={2025}
}

@inproceedings{momentgpt,
  title={Zero-shot Video Moment Retrieval via Off-the-shelf Multimodal Large Language Models},
  author={Xu, Yifang and Sun, Yunzhuo and Zhai, Benxiang and Li, Ming and Liang, Wenxin and Li, Yang and Du, Sidan},
  booktitle={Proceedings of the AAAI Conference on Artificial Intelligence},
  volume={39},
  number={9},
  pages={8978--8986},
  year={2025},
  doi={10.1609/aaai.v39i9.32971}
}

@inproceedings{guo2024vtgllm,
  title={{VTG-LLM}: Integrating Timestamp Knowledge into Video {LLMs} for Enhanced Video Temporal Grounding},
  author={Guo, Yongxin and Liu, Jingyu and Li, Mingda and Cheng, Dingxin and Tang, Xiaoying and Sui, Dianbo and Liu, Qingbin and Chen, Xi and Zhao, Kevin},
  booktitle={Proceedings of the AAAI Conference on Artificial Intelligence},
  volume={39},
  number={3},
  pages={3302--3310},
  year={2025},
  doi={10.1609/aaai.v39i3.32341}
}

@inproceedings{lita,
  title={{LITA}: Language Instructed Temporal-Localization Assistant},
  author={Huang, De-An and Liao, Shijia and Radhakrishnan, Subhashree and Yin, Hongxu and Molchanov, Pavlo and Yu, Zhiding and Kautz, Jan},
  booktitle={European Conference on Computer Vision (ECCV)},
  year={2024}
}

@inproceedings{taprompting,
  title={{TA-Prompting}: Enhancing Video Large Language Models for Dense Video Captioning via Temporal Anchors},
  author={Cheng, Wei-Yuan and Chang, Kai-Po and Huang, Chi-Pin and Yang, Fu-En and Wang, Yu-Chiang Frank},
  booktitle={Proceedings of the IEEE/CVF Winter Conference on Applications of Computer Vision (WACV)},
  year={2026}
}

@inproceedings{zhou2018end,
  title     = {End-to-End Dense Video Captioning with Masked Transformer},
  author    = {Zhou, Luowei and Zhou, Yingbo and Corso, Jason J. and Socher, Richard and Xiong, Caiming},
  booktitle = {Proceedings of the IEEE Conference on Computer Vision and Pattern Recognition (CVPR)},
  pages     = {8739--8748},
  year      = {2018},
  doi       = {10.1109/CVPR.2018.00911}
}

@inproceedings{li2018jointly,
  title={Jointly Localizing and Describing Events for Dense Video Captioning},
  author={Li, Yehao and Yao, Ting and Pan, Yingwei and Chao, Hongyang and Mei, Tao},
  booktitle={Proceedings of the IEEE Conference on Computer Vision and Pattern Recognition (CVPR)},
  pages={7492--7500},
  year={2018},
  doi={10.1109/CVPR.2018.00782}
}

@inproceedings{mun2019streamlined,
  title={Streamlined dense video captioning},
  author={Mun, Jonghwan and Yang, Linjie and Ren, Zhou and Xu, Ning and Han, Bohyung},
  booktitle={2019 IEEE/CVF Conference on Computer Vision and Pattern Recognition (CVPR)},
  pages={6581--6590},
  year={2019},
  organization={IEEE}
}

@article{wang2020event,
  title={Event-centric hierarchical representation for dense video captioning},
  author={Wang, Teng and Zheng, Huicheng and Yu, Mingjing and Tian, Qian and Hu, Haifeng},
  journal={IEEE Transactions on Circuits and Systems for Video Technology},
  volume={31},
  number={5},
  pages={1890--1900},
  year={2020},
  publisher={IEEE}
}

@inproceedings{wang2021end,
  title={End-to-end dense video captioning with parallel decoding},
  author={Wang, Teng and Zhang, Ruimao and Lu, Zhichao and Zheng, Feng and Cheng, Ran and Luo, Ping},
  booktitle={2021 IEEE/CVF International Conference on Computer Vision (ICCV)},
  pages={6827--6837},
  year={2021},
  organization={IEEE}
}

@article{wang2023learning,
  title={Learning grounded vision-language representation for versatile understanding in untrimmed videos},
  author={Wang, Teng and Zhang, Jinrui and Zheng, Feng and Jiang, Wenhao and Cheng, Ran and Luo, Ping},
  journal={arXiv preprint arXiv:2303.06378},
  year={2023}
}

@inproceedings{maaz2024video,
  title={Video-chatgpt: Towards detailed video understanding via large vision and language models},
  author={Maaz, Muhammad and Rasheed, Hanoona and Khan, Salman and Khan, Fahad},
  booktitle={Proceedings of the 62nd Annual Meeting of the Association for Computational Linguistics (Volume 1: Long Papers)},
  pages={12585--12602},
  year={2024}
}

@article{qian2024momentor,
  title={Momentor: Advancing video large language model with fine-grained temporal reasoning},
  author={Qian, Long and Li, Juncheng and Wu, Yu and Ye, Yaobo and Fei, Hao and Chua, Tat-Seng and Zhuang, Yueting and Tang, Siliang},
  journal={arXiv preprint arXiv:2402.11435},
  year={2024}
}

@inproceedings{mueller2024multi,
  title={Multi-task transfer matters during instruction-tuning},
  author={Mueller, David and Dredze, Mark and Andrews, Nicholas},
  booktitle={Findings of the Association for Computational Linguistics: ACL 2024},
  pages={14880--14891},
  year={2024}
}

@article{chen2024coin,
  title={Coin: A benchmark of continual instruction tuning for multimodel large language models},
  author={Chen, Cheng and Zhu, Junchen and Luo, Xu and Shen, Heng T and Song, Jingkuan and Gao, Lianli},
  journal={Advances in neural information processing systems},
  volume={37},
  pages={57817--57840},
  year={2024}
}

@article{lambert2024tulu,
  title={Tulu 3: Pushing frontiers in open language model post-training},
  author={Lambert, Nathan and Morrison, Jacob and Pyatkin, Valentina and Huang, Shengyi and Ivison, Hamish and Brahman, Faeze and Miranda, Lester James V and Liu, Alisa and Dziri, Nouha and Lyu, Shane and others},
  journal={arXiv preprint arXiv:2411.15124},
  year={2024}
}

@article{hsu2026rethinking,
  title   = {Rethinking Agentic Search with Pi-Serini: Is Lexical Retrieval Sufficient?},
  author  = {Tz-Huan Hsu and Jheng-Hong Yang and Jimmy Lin},
  year    = {2026},
  journal = {arXiv preprint arXiv: 2605.10848}
}

@article{clarke2026boolean,
  title={Boolean queries are all you need?},
  author={Clarke, Charles LA and Smucker, Mark D},
  journal={arXiv preprint arXiv:2607.11362},
  year={2026}
}

@inproceedings{zhang2026recursive,
  title     = {Recursive Language Models},
  author    = {Zhang, Alex and Khattab, Omar and Kraska, Tim},
  booktitle = {The Fortieth Annual Conference on Neural Information Processing Systems},
  year      = {2026},
  url       = {https://openreview.net/forum?id=ColZtoh6As}
}

@inproceedings{rauf2026hpp,
  title={HPP: Hierarchical Programmatic Probing for Long Video Understanding by Decoupling Perception and Reasoning},
  author={Rauf, Awais and Hasssan, Ahmed and Slabaugh, Gregory},
  booktitle={Proceedings of the 2026 Conference on Empirical Methods in Natural Language Processing},
  pages={53993--54020},
  year={2026}
}

@inproceedings{zhang2026thinking,
  title={Thinking with videos: Multimodal tool-augmented reinforcement learning for long video reasoning},
  author={Zhang, Haoji and Gu, Xin and Li, Jiawen and Ma, Chixiang and Bai, Sule and Zhang, Chubin and Zhang, Bowen and Zhou, Zhichao and He, Dongliang and Tang, Yansong},
  booktitle={Proceedings of the IEEE/CVF Conference on Computer Vision and Pattern Recognition},
  pages={32903--32914},
  year={2026}
}

@inproceedings{zeng2025timesuite,
  title={Timesuite: Improving mllms for long video understanding via grounded tuning},
  author={Zeng, Xiangyu and Li, Kunchang and Wang, Chenting and Li, Xinhao and Jiang, Tianxiang and Yan, Ziang and Li, Songze and Shi, Yansong and Yue, Zhengrong and Wang, Yi and others},
  booktitle={International Conference on Learning Representations},
  volume={2025},
  pages={38057--38081},
  year={2025}
}

@article{zhang2024llava,
  title={Llava-video: Video instruction tuning with synthetic data},
  author={Zhang, Yuanhan and Wu, Jinming and Li, Wei and Li, Bo and Ma, Zejun and Liu, Ziwei and Li, Chunyuan},
  journal={arXiv preprint arXiv:2410.02713},
  year={2024}
}

@misc{li2025videochatr1,
      title={VideoChat-R1: Enhancing Spatio-Temporal Perception via Reinforcement Fine-Tuning}, 
      author={Xinhao Li and Ziang Yan and Desen Meng and Lu Dong and Xiangyu Zeng and Yinan He and Yali Wang and Yu Qiao and Yi Wang and Limin Wang},
      year={2025},
      eprint={2504.06958},
      archivePrefix={arXiv},
      primaryClass={cs.CV},
      url={https://arxiv.org/abs/2504.06958}, 
}

@inproceedings{miech2019howto100m,
  title={Howto100m: Learning a text-video embedding by watching hundred million narrated video clips},
  author={Miech, Antoine and Zhukov, Dimitri and Alayrac, Jean-Baptiste and Tapaswi, Makarand and Laptev, Ivan and Sivic, Josef},
  booktitle={Proceedings of the IEEE/CVF international conference on computer vision},
  pages={2630--2640},
  year={2019}
}

@inproceedings{zengtimesuite,
  title={TimeSuite: Improving MLLMs for Long Video Understanding via Grounded Tuning},
  author={Zeng, Xiangyu and Li, Kunchang and Wang, Chenting and Li, Xinhao and Jiang, Tianxiang and Yan, Ziang and Li, Songze and Shi, Yansong and Yue, Zhengrong and Wang, Yi and others},
  booktitle={The Thirteenth International Conference on Learning Representations},
  year={2025}
}

@inproceedings{huang2024vtimellm,
  title={Vtimellm: Empower llm to grasp video moments},
  author={Huang, Bin and Wang, Xin and Chen, Hong and Song, Zihan and Zhu, Wenwu},
  booktitle={Proceedings of the IEEE/CVF Conference on Computer Vision and Pattern Recognition},
  pages={14271--14280},
  year={2024}
}

@inproceedings{
guo2024trace,
title={{TRACE}: Temporal Grounding Video {LLM}  via Causal Event Modeling},
author={Yongxin Guo and Jingyu Liu and Mingda Li and Qingbin Liu and Xi Chen and Xiaoying Tang},
booktitle={The Thirteenth International Conference on Learning Representations},
year={2025}
}

@misc{comanici2025gemini25pushingfrontier,
      title={Gemini 2.5: Pushing the Frontier with Advanced Reasoning, Multimodality, Long Context, and Next Generation Agentic Capabilities}, 
      author={Gheorghe Comanici and Eric Bieber and Mike Schaekermann and Ice Pasupat and et.al.},
      year={2025},
      eprint={2507.06261},
      archivePrefix={arXiv},
      primaryClass={cs.CL},
}

@inproceedings{oncescu2021querydvideodatasethighquality,
  title={Queryd: A video dataset with high-quality text and audio narrations},
  author={Oncescu, Andreea-Maria and Henriques, Joao F and Liu, Yang and Zisserman, Andrew and Albanie, Samuel},
  booktitle={ICASSP 2021-2021 IEEE International Conference on Acoustics, Speech and Signal Processing (ICASSP)},
  pages={2265--2269},
  year={2021},
  organization={IEEE}
}

@article{regneri2013tacos,
  title={Grounding action descriptions in videos},
  author={Regneri, Michaela and Rohrbach, Marcus and Wetzel, Dominikus and Thater, Stefan and Schiele, Bernt and Pinkal, Manfred},
  journal={Transactions of the Association for Computational Linguistics},
  volume={1},
  pages={25--36},
  year={2013},
  publisher={MIT Press One Rogers Street, Cambridge, MA 02142-1209, USA journals-info~…}
}

@inproceedings{didemo,
  title={Localizing moments in video with natural language},
  author={Anne Hendricks, Lisa and Wang, Oliver and Shechtman, Eli and Sivic, Josef and Darrell, Trevor and Russell, Bryan},
  booktitle={Proceedings of the IEEE international conference on computer vision},
  pages={5803--5812},
  year={2017}
}

@article{shao2024deepseekmath,
  title={Deepseekmath: Pushing the limits of mathematical reasoning in open language models},
  author={Shao, Zhihong and Wang, Peiyi and Zhu, Qihao and Xu, Runxin and Song, Junxiao and Bi, Xiao and Zhang, Haowei and Zhang, Mingchuan and Li, YK and Wu, Yang and others},
  journal={arXiv preprint arXiv:2402.03300},
  year={2024}
}

@inproceedings{zellers2022merlotreserve,
  title={Merlot reserve: Neural script knowledge through vision and language and sound},
  author={Zellers, Rowan and Lu, Jiasen and Lu, Ximing and Yu, Youngjae and Zhao, Yanpeng and Salehi, Mohammadreza and Kusupati, Aditya and Hessel, Jack and Farhadi, Ali and Choi, Yejin},
  booktitle={Proceedings of the IEEE/CVF conference on computer vision and pattern recognition},
  pages={16375--16387},
  year={2022}
}

@inproceedings{wang2023internvid,
  title={Internvid: A large-scale video-text dataset for multimodal understanding and generation},
  author={Wang, Yi and He, Yinan and Li, Yizhuo and Li, Kunchang and Yu, Jiashuo and Ma, Xin and Li, Xinhao and Chen, Guo and Chen, Xinyuan and Wang, Yaohui and others},
  booktitle={International Conference on Learning Representations},
  volume={2024},
  pages={42055--42079},
  year={2024}
}
}

\section*{Supplementary Material}
This supplement describes the segment-detail rubric and its selection, training and evaluation procedures, additional reward-weight results, and qualitative examples. 

\section{Segment-Detail Verification}
\label{supp:rubrics}
Given a generated description, the implementation parses lines of the form \texttt{start-end s: description}, clips the end timestamp to the video duration when available, and discards intervals shorter than 0.5 seconds. Up to two parsed segments are sampled from each rollout. The frozen base VLM receives the corresponding video clip, the segment description, and a separate question for each selected rubric. Segment clips are decoded at 2 fps, with at most 32 frames and 230,400 pixels per frame. The 2B and 4B configurations use their respective frozen base models as teachers.

\begin{table}[h]
\centering\small
\caption{Rubric selection in the checked-in implementation. Object and action are always evaluated; other rubrics are selected by lexical cues in the segment description. These rules identify \emph{mentioned} details and do not guarantee that all relevant details are evaluated.}
\label{tab:supp_rubrics}
\begin{tabular}{p{.22\linewidth}p{.68\linewidth}}
\toprule
Rubric & Examples of selection cues \\
\midrule
Object, action & Always selected \\
On-screen text & Quoted text; text, sign, reads, logo, label, written \\
Attributes & Colors, materials, sizes, shapes, or clothing terms \\
Count & Numerals; two--twelve, several, pair, group, many \\
Named entities & Capitalized words outside the beginning of a sentence, with common pronouns and articles filtered \\
Temporal & then, before, while, begins, later, ends, returns \\
Spatial & next to, behind, under, between, inside, left, right, background \\
\bottomrule
\end{tabular}
\end{table}

Table~\ref{tab:supp_rubrics} summarizes the eight rubrics. Object and action are always evaluated, while the remaining rubrics are selected using lexical cues in the segment description. Cue matching is case-insensitive except for the named-entity rule, and at most six distinct cue strings per rubric are included in the teacher prompt. Because these heuristics may miss paraphrases or trigger on words that do not express the intended category, the resulting score is not a complete measure of visual fidelity or omitted information.

The teacher is asked whether the mentioned details match the clip, with answers 0 (no match), 1 (partial match), and 2 (match). Let $p_{0},p_{1},p_{2}$ be the next-token probabilities, renormalized over these three answers. The rubric score is $(p_{1}+2p_{2})/2$. Scores are averaged over selected rubrics and then over scored segments. The teacher sees only the relevant clip, while the policy sees the whole sampled video. The question template is:
\begin{quote}\small
This clip is the part of a longer video from [start] to [end]. Another model wrote this description of it: [description]. Look only at the [rubric] that the description mentions [cues]. Do they match what the clip shows? 0 = they do not match; 1 = they partly match; 2 = they match. Answer with 0, 1 or 2.
\end{quote}
The implementation reuses the shared clip and prompt prefix across rubric calls. This score verifies the accuracy of mentioned details, but it does not directly penalize omissions of objects or events.

\section{Training and Evaluation Details}
The released configuration uses GRPO groups of eight, a batch size of 16 videos, three training epochs, a constant learning rate of $10^{-5}$, LoRA rank 128 and scaling 256 on language-model linear layers, and a KL coefficient 0.01. Rollouts use temperature 1 and top-$p$ 1, with a 1,024-token response limit. The configured reward is temporal localization plus 0.2 times the binary format reward plus 0.2 times segment detail. Training video sampling is 2 fps with at most 128 frames. The frozen base reader receives only the generated description and query, and returns an interval in an answer-tagged JSON object. The query is withheld from the description policy.

\paragraph{Policy and reader prompts.} The following policy prompt is the checked-in training prompt; the query is supplied only to the reader.
\begin{quote}\small
Produce a TIMESTAMPED summary of this video clip that another person could use to find exactly when things happen, without watching it. Write a list of events in the order they occur. For each event give the start and end time in seconds, measured from the start of the clip, and a short factual description of actions, people, objects, and any visible on-screen text. Be temporally precise and cover the whole clip from start to finish. Report only what is clearly visible; do not invent events or details, and do not repeat the same event.
\end{quote}
The reader instruction is: ``You are given a timestamped summary of a video and a query describing a moment in it. Using ONLY the summary, determine when the described moment occurs. Output the start and end time in seconds as JSON inside answer tags, for example \texttt{<answer>\{"time": [12.0, 18.5]\}</answer>}. Output only the answer tag.'' The policy prompt above is condensed for readability; the exact wording and example are in \texttt{prompts/caption.txt}, and the reader instruction is in \texttt{prompts/answer.txt}. These are training prompts.

\paragraph{Degeneration check.} The checked-in format validator requires an end-of-sequence token, at least one canonical timestamp header, no preamble, and no non-canonical headers. The latest end time must be at most 1.1 times the known video duration. A summary is rejected if any pair of segment word sets has Jaccard similarity of at least 0.8 (for segments containing at least four distinct words), or if the repeated-word 8-gram fraction is at least 0.2. These checks discourage certain loops and malformed outputs but do not establish factual correctness or complete temporal coverage.

\paragraph{Evaluation.} A fixed text-only reader predicts a single interval from the query and description. For a predicted interval $P$ and reference interval $G$, temporal IoU is $|P\cap G|/|P\cup G|$; R1@$m$ is the percentage of queries with IoU at least $m$, and mIoU is the mean IoU. For multiple reference intervals, the main paper specifies the maximum IoU. The main paper reports results using a Qwen3.6-35B-A3B text reader and a 768-frame evaluation cap. All ActivityNet Captions results use the val\_2 split.

\section{Additional Quantitative Analysis}
\label{supp:additional}
\begin{figure}[t]
\centering
\includegraphics[width=\linewidth]{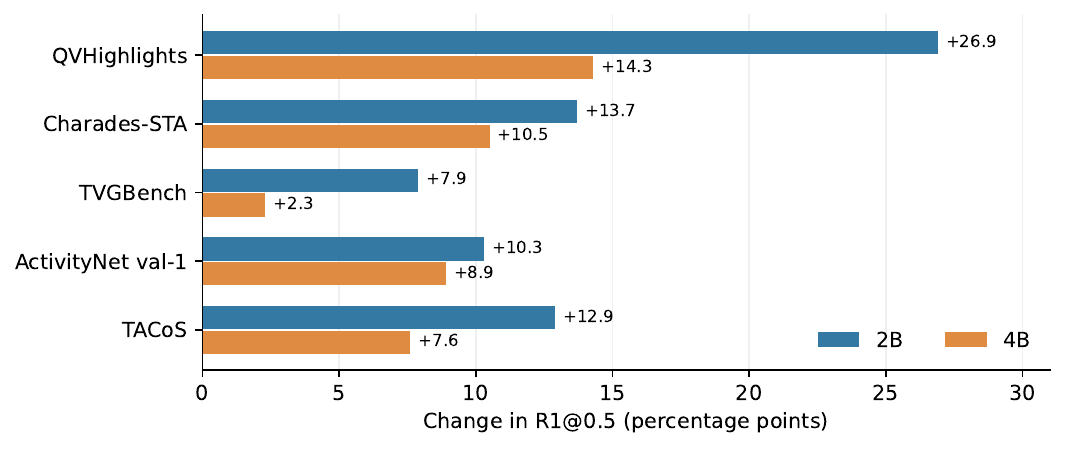}
\caption{Change in R1@0.5 from the corresponding Qwen3-VL base to SegDetail. Values are differences in percentage points calculated from the main-paper tables, not additional independent runs.}
\label{fig:supp_gains}
\end{figure}

Figure~\ref{fig:supp_gains} plots differences calculated directly from the main paper's same-reader tables. Both model sizes show gains across all five reported datasets, although the magnitude varies substantially by dataset and model size. These differences are descriptive; the available tables do not report uncertainty or paired significance tests. ActivityNet values in this figure are from val\_2, and TACoS values are from the test comparison.

\subsection{Paired TVGBench Source Breakdown}
\begin{figure}[t]
\centering
\includegraphics[width=\linewidth]{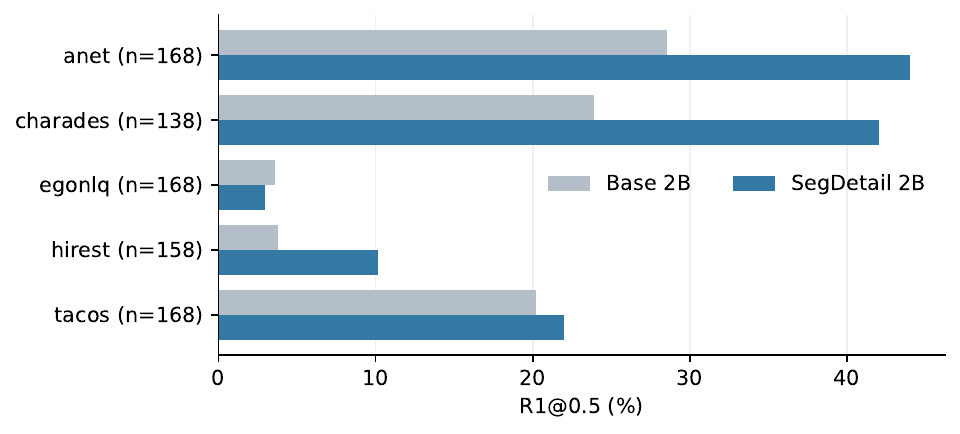}
\caption{Paired TVGBench source breakdown for the archived 2B base and epoch-3 SegDetail predictions. The same 800 query indices and text reader are used for both models. Counts are queries, not independent videos.}
\label{fig:supp_sources}
\end{figure}

The aggregate score can conceal differences between video domains. We therefore reanalyzed the archived 2B base and SegDetail epoch-3 predictions using the Qwen3.6-35B-A3B reader. The two files contain the same 800 unique query indices; for every pair, source and reference interval agree. Figure~\ref{fig:supp_sources} and Table~\ref{tab:supp_sources} use the saved per-query IoUs. We count a newly successful query when the base IoU is below 0.5 and the SegDetail IoU is at least 0.5, and a lost success when the reverse occurs. Queries that remain on the same side of the threshold are excluded from both counts. The difference between these counts, divided by $n$, equals the R1@0.5 change.

\begin{table}[t]
\centering\small
\caption{Paired query-level TVGBench analysis. $+$ and $-$ count newly successful and lost queries at IoU 0.5. Values are computed from saved, rounded IoUs; source groups share videos and have different sizes.}
\label{tab:supp_sources}
\resizebox{\linewidth}{!}{%
\begin{tabular}{lrrrrrrr}
\toprule
Source & $n$ & Base R1 & Ours R1 & Base mIoU & Ours mIoU & $+$ & $-$ \\
\midrule
ActivityNet & 168 & 28.6 & 44.0 & 30.9 & 41.2 & 39 & 13 \\
Charades & 138 & 23.9 & 42.0 & 35.6 & 44.1 & 36 & 11 \\
EgoNLQ & 168 & 3.6 & 3.0 & 7.8 & 6.4 & 3 & 4 \\
HiREST & 158 & 3.8 & 10.1 & 8.0 & 12.9 & 11 & 1 \\
TACoS & 168 & 20.2 & 22.0 & 21.0 & 26.8 & 15 & 12 \\
\midrule
All & 800 & 15.9 & 23.8 & 20.2 & 25.8 & 104 & 41 \\
\bottomrule
\end{tabular}}
\end{table}s

The net improvement is 63 queries: 104 newly reach an IoU 0.5 and 41 fall below it. ActivityNet and Charades account for much of the gain, whereas EgoNLQ remains challenging for both models and loses one successful query. TACoS mIoU rises by 5.7 points while R1@0.5 rises by only 1.8 points, indicating that average overlap and thresholded success can tell different stories. These source groups are components of TVGBench, not the separate full-benchmark evaluations in the main paper. Repeated questions may share videos; the counts should not be treated as independent observations, and this comparison does not quantify variation across training runs or establish statistical significance. 

\paragraph{Interpreting the reward ablation.} The reward-component ablation in the main paper provides complementary evidence: adding detail to temporal localization alone increases R@0.5 from 19.6 to 22.9, but also increases R8 from 14.6 to 23.9. Adding the format term to that combination lowers R8 to 6.7 while R@0.5 remains 22.2. These comparisons support the proposed division of labor between task utility and repetition control, although the measured downstream gain does not independently establish factual accuracy of individual details. The format-and-detail combination without localization reaches only 10.9 R@0.5, illustrating that low repetition alone is insufficient for this task.

\begin{table}[t]
\centering\small
\caption{Additional segment-detail weight ablation on a TVGBench subset, Qwen3-VL-2B. R8 is mean repeated 8-gram percentage.}
\label{tab:supp_weight}
\begin{tabular}{lccccc}
\toprule
Weight & mIoU & R@0.3 & R@0.5 & R@0.7 & R8 $\downarrow$ \\
\midrule
0.0 & 23.6 & 33.7 & 21.2 & 10.4 & 19.7 \\
0.2 & 25.0 & 36.2 & 22.2 & 11.6 & 6.7 \\
0.5 & 22.8 & 33.7 & 20.1 & 10.8 & 3.1 \\
\bottomrule
\end{tabular}
\end{table}

\begin{figure}[t]
\centering
\includegraphics[width=.47\textwidth]{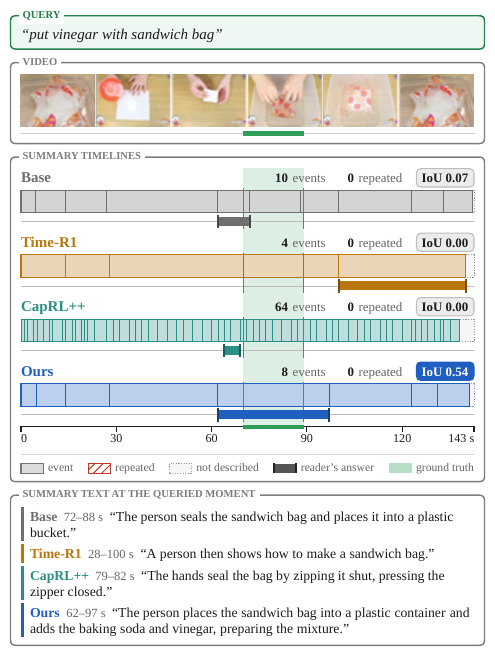}
\caption{Additional qualitative example: query-specific localization from descriptions of an experiment involving a sandwich bag. Event bars represent generated segments; the figure also shows the reader's answer and reference interval.}
\label{fig:supp_vinegar}
\end{figure}
\begin{figure*}[t]
\centering
\includegraphics[width=.96\textwidth]{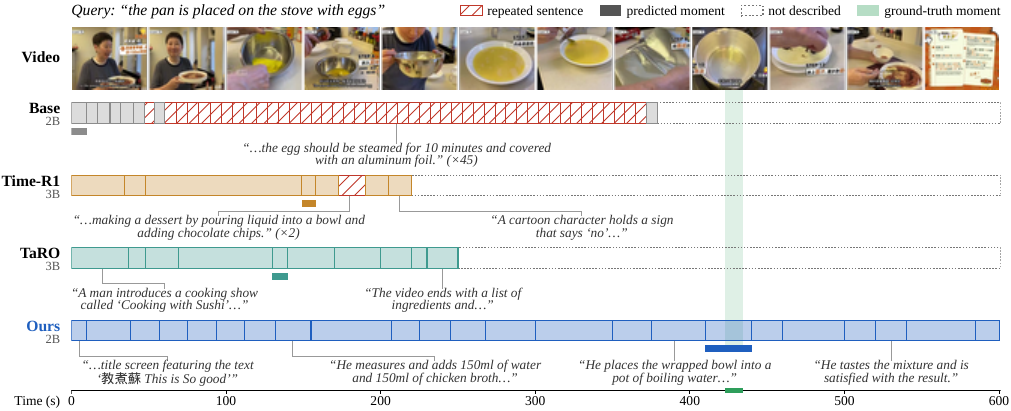}
\caption{Additional long-video example comparing event timelines and selected generated text. Repetition and missing descriptions can limit localization even when a summary contains many segments.}
\label{fig:supp_long}
\end{figure*}

Table~\ref{tab:supp_weight} complements the reward-component ablation in the main paper. In these recorded results, increasing the detail weight from 0.2 to 0.5 lowers R8 but also lowers mIoU and R@0.5. This comparison does not isolate the cause of the repetition change, and a single setting should not be interpreted as evidence of a general monotonic relationship.

\section{Additional Qualitative Examples}
Figures~\ref{fig:supp_vinegar} and \ref{fig:supp_long} show existing examples from the project. In the vinegar example, the queried detail appears in our displayed segment and the reader's interval overlaps the reference more closely than the displayed alternatives. The long cooking example illustrates a different challenge: a description may cover a long sequence while repeating text or omitting the queried moment. These selected examples illustrate possible behaviors and are not estimates of population frequency.

\end{document}